\documentclass[journal]{IEEEtran}

\usepackage{cite}
\usepackage{amsmath,amssymb,amsfonts}

\usepackage{graphicx}
\usepackage{xcolor}
\usepackage{booktabs,array}
\graphicspath{{figures/}}

\usepackage{siunitx}
\usepackage{textcomp}
\usepackage{microtype}
\usepackage{hyperref}
\hypersetup{hidelinks}

\AtBeginDocument{%
  \setlength{\abovedisplayskip}{4pt plus 1pt minus 1pt}%
  \setlength{\belowdisplayskip}{4pt plus 1pt minus 1pt}%
  \setlength{\abovedisplayshortskip}{2pt}%
  \setlength{\belowdisplayshortskip}{2pt}}

\title{EchoVerse: Learning a Probabilistic Volume--Time Analog for Echocardiographic Ejection Fraction}

\author{K. Ekambaram, A. Arnab, P. Herbst, R. P. Theart%
\vspace{-1\baselineskip}
\thanks{This work was supported in part by Stellenbosch University, the National Research Foundation of South Africa (NRF) under Thuthuka Grant TTK240321210363, and the Bongani Mayosi Netcare Clinical Scholarship. (\textit{Corresponding author: Kamlin Ekambaram.})}%
\thanks{K. Ekambaram is with the Institute for Biomedical Engineering, Stellenbosch University, Stellenbosch 7600, South Africa (e-mail: 22339167@sun.ac.za).}%
\thanks{R. P. Theart is with the Department of Electrical and Electronic Engineering, Stellenbosch University, Stellenbosch 7600, South Africa (e-mail: rptheart@sun.ac.za).}%
\thanks{P. Herbst is with the Division of Cardiology, Department of Medicine, Stellenbosch University and Tygerberg Hospital, Cape Town 7505, South Africa (e-mail: pgherbst@sun.ac.za).}%
}

\begin{document}

\bstctlcite{IEEEexample:BSTcontrol}
\maketitle


\begin{abstract}
Bedside diagnosis is probabilistic: how much a finding should revise a prior belief depends not only on its value but on the reliability of the process that produced it. Automated echocardiography often returns left ventricular ejection fraction (EF) as a single number, concealing its uncertainty and constituent volumes. As a ratio derived from end-diastolic and end-systolic volumes (EDV, ESV), EF permits proportional errors to offset: a correct ratio can conceal a heart measured at the wrong size. We present EchoVerse, a video transformer developed solely on the EchoNet-Dynamic dataset to learn a ventricular volume--time analog rather than regress EF directly. Prior to volume supervision, the self-supervised encoder exhibited cardiac phase encoding and ventricular wall attention under frozen-encoder interrogation. From study-level volumes alone, a weakly supervised read-out learns quantile-indexed trajectories; stitched across held-out cines, the analog tracks segmentation-derived cavity area (median \textit{r}~=~0.923). Opposing soft extrema yield EDV and ESV distributions, coupled under a validation-selected dependence to derive EF. Against external biplane references, EchoVerse achieved competitive zero-shot EF accuracy (mean absolute error 8.17~pp; best benchmark 7.45~pp), yet underestimated EDV by 36.7~mL on average, an error that EF alone could not expose. Its 90\% EF intervals covered 73.3\% of references versus 41.6\% for a conditional diffusion model, though neither reached nominal coverage. By exposing the volume--time analog, temporal selection, attribution, constituent uncertainty, and dependence, EchoVerse makes the measurement behind EF structurally inspectable rather than a matter of numerical agreement alone.
\end{abstract}


\section{Introduction}\label{sec:introduction}

Since its introduction to clinical medicine in the 1960s, left ventricular ejection fraction (EF), considered a measure of systolic function, has become a cornerstone of cardiovascular diagnostics \cite{Packer2024EFHF,Kober2026ESCGuidelinesHF}.
However, its clinical utility as a bedside diagnostic finding lies in its potential to shift the probabilities upon which management decisions depend \cite{Pauker1980}. The weight assigned by a clinician to a bedside EF depends on the trustworthiness of the finding, judged, in part, by its history---from acquisition through measurement to interpretation. With opaque provenance, then, by how much can a naked EF justifiably shift diagnostic probabilities?

Consider an acutely dyspneic patient in whom impaired left ventricular systolic function is suspected. AI-assisted echocardiography might return an EF of 52\%, which may allay that suspicion. Yet the number reveals nothing of ventricular size and little of ventricular dynamics. Furthermore, many models learn EF from clinical references that are themselves subject to measurement variability \cite{Yuan2021}---without a read-out that makes the derivation or uncertainty of the estimate explicit.

Moreover, EF is an inherently fragile regression target. It is computed as ${\mathrm{EF}=100(1-\mathrm{ESV}/\mathrm{EDV})}$, where the end-diastolic volume (EDV) and end-systolic volume (ESV) are obtained by selecting respective end-diastolic (ED) and end-systolic (ES) frames with the largest and smallest cavities within a cycle---often guided by an electrocardiogram (ECG)---and tracing each cavity \cite{Lang2015ChamberQuantification}. A ratio forgets scale: for any $c>0$, ${\mathrm{EF}(c\cdot\mathrm{EDV},\, c\cdot\mathrm{ESV})=\mathrm{EF}(\mathrm{EDV},\, \mathrm{ESV})}$. Thus, proportional errors can offset, canceling when equal and propagating when not; agreement on EF is therefore insufficient evidence of agreement on ventricular size. For example, a model that underestimates both volumes by 30\% returns the correct EF, concealing a heart of the wrong size and discarding clinically relevant volume information \cite{Packer2024EFHF}.

Models trained on EF alone need not recover these volumes and, while volume supervision supplies information about scale, separate volume heads need not represent the process connecting the two measurements. Study-level volume supervision provides a single pair of volume labels for an otherwise information-rich, multi-cycle video sequence, leaving the intermediate volumes unspecified. Since EDV and ESV are, themselves, measurements of a more fundamental phenomenon---changing ventricular volume over time---a shared volume--time analog provides a natural basis for reading both volume distributions from opposing extrema and propagating their joint uncertainty to EF.

We introduce EchoVerse, an uncertainty-aware framework that learns a volume--time analog from study-level volumes (Fig.~\ref{fig:framework}d2). The learned analog, temporal selection, anatomical attribution, constituent volumes, and predictive uncertainty are open to examination against the image, ECG, or reference---a property we call \emph{structural inspectability}. Our contributions are:

\begin{enumerate}
    \item A weakly supervised shared-trajectory quantile read-out that derives EDV and ESV distributions from opposing soft extrema, propagates their uncertainty to EF under a validation-selected dependence, and admits baseline-relative attribution of volume excursion;
    \item A frozen-encoder probe audit that interrogates cardiac phase encoding and ventricular wall attention before any volume supervision; and
    \item A controlled evaluation of read-out structure, external adaptation, reference convention, uncertainty, and ventricular dynamics showing what EF agreement can conceal.
\end{enumerate}

\section{Related Work}\label{sec:related-work}

\textbf{EF and its constituents.} Prior work has advanced video-based EF estimation through diverse approaches---R(2+1)D networks \cite{Ouyang2020}, transformers \cite{Reynaud2021UVT}, temporal graphs \cite{Mokhtari2022EchoGNN}, continuous representations \cite{Maani2024CoReEcho}, and vision--language alignment \cite{Christensen2024EchoCLIP}---while largely retaining EF itself as the primary prediction target, with EchoNet-Dynamic additionally using segmentation to locate cardiac cycles \cite{Ouyang2020}. Others expose volumes: early EchoNet compared direct EF regression with volume derivation \cite{Ghorbani2020EchoNet}, and PanEcho predicts EDV, ESV, and EF via separate heads \cite{Holste2025PanEcho}. Closest to our framing, Han and Kim use a hard-extremum volume bottleneck to show that EF-only supervision leaves physical scale unidentified \cite{Han2026VolumeGrounding}. EchoVerse instead learns volume-supervised quantile trajectories and propagates uncertainty from their opposing soft extrema to EF under a stated dependence.

\textbf{Physiology learned before measurement.} Dai et al.\ exploit cardiac periodicity directly through cyclical self-supervision \cite{Dai2023CyclicalSelfSupervision}. Masked video reconstruction \cite{Tong2022VideoMAE,Huang2023MGMAE} and latent prediction have since been applied to echocardiography \cite{Zhang2026EchoVisionFM,Munim2026EchoJEPA}. For a read-out supervised by two volumes alone, the pertinent question is whether pretraining has already encoded the anatomy and timing underlying those measurements.

\textbf{Uncertainty that can be inspected.} Quantile regression estimates conditional distributions \cite{Koenker1978RegressionQuantiles}, and proper scoring rules evaluate them \cite{Gneiting2007ProperScoringRules}. The conditional diffusion model MCSDR samples an EF distribution directly \cite{Lv2026GenerativeRegressionLVEF}, leaving the uncertainty of the constituent volumes and their dependence unresolved. EchoVerse instead predicts each volume's distribution and selects, then states, the dependence used to combine them---making both the component uncertainty and the dependence inspectable.

\section{Methods}\label{sec:methods}

\begin{figure*}[t]
  \centering
  \includegraphics[width=\textwidth]{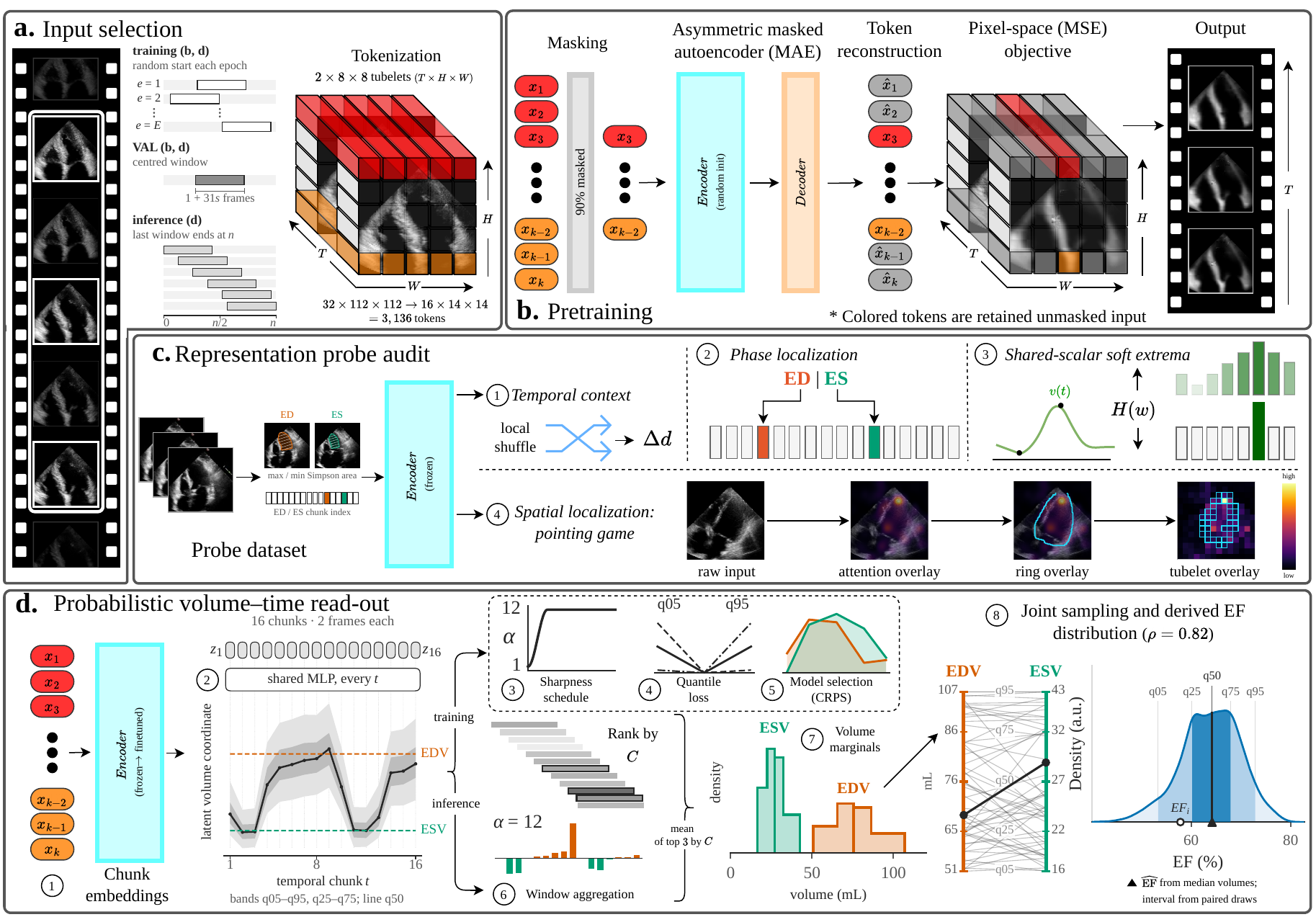}
  \caption{EchoVerse, traced through one internal-test study ($n=288$ frames; reference EF 67.6\%). (a)~Input selection: 32 frames sampled at $s=4$ span 125 frames, yielding 3,136 tokens per window (12 inference windows here). (b)~Masked autoencoder (MAE) pretraining reconstructs masked tubelets (90\% masking). (c)~Frozen-encoder probes use expert tracings as phase and anatomical references, with ED/ES assigned by largest/smallest traced cavity area: (c1)~context shift $\Delta d$, (c2)~phase localization, (c3)~soft-extremum entropy $H(w)$, (c4)~wall-ring pointing. (d)~Probabilistic volume--time read-out: spatial pooling and a shared multilayer perceptron (MLP) construct five quantile-indexed trajectories (d1--d2), with opposing soft extrema reading EDV and ESV (dashed). Training ramps $\alpha$ to 12 (d3), fits the pinball loss (d4), and selects checkpoints by validation CRPS (d5). Inference averages volume quantiles from the three windows ranked highest by $C$ (d6) and couples the marginals through a Gaussian copula ($\rho=0.82$; 2,000 draws; d7--d8). Median volumes (75.5/27.0~mL) give EF 64.2\%, with 50\% and 90\% intervals of 60.2--68.0\% and 53.3--72.9\%.}
  \label{fig:framework}
  \vspace{-0.5\baselineskip}
\end{figure*}

Learning a volume--time analog from study-level volumes requires inferring cardiac dynamics that the labels do not, \emph{prima facie}, reveal. EchoVerse separates representation learning from measurement: we pretrain by masked video reconstruction, audit the frozen encoder, then fit the weakly supervised volume--time read-out and derive EF uncertainty (Fig.~\ref{fig:framework}).

\subsection{Input Selection and Tokens}\label{sec:input-tokenization}

Frames are resized to the released EchoNet-Dynamic resolution ($112\times112$) \cite{Ouyang2020}. Ultrasound-sector masking uses EchoROI for EchoNet-Dynamic \cite{Ekambaram2026EchoROI} and the supplied region-of-interest (ROI) masks for the external cohort \cite{Ekambaram2026MIMICIVECHOExtLVVOLUMES}, excluding the ECG and vendor overlays, including depth scales. Each window samples 32 frames at a length-based stride ($s=1$, 2, or 4 for $<64$, 64--159, and $\geq160$ frames; Fig.~\ref{fig:framework}a). A ViViT-Base encoder \cite{Arnab2021ViViT} embeds non-overlapping $2\times8\times8$ tubelets ($T\times H\times W$) on a $16\times14\times14$ token grid. Spatial averaging of the encoded tokens gives 16 \emph{chunk} embeddings $\{z_t\}_{t=1}^{16}$, each representing two sampled frames.

\subsection{Pretraining and the Probe Audit}\label{sec:repr-diagnostics}

We pretrain a masked autoencoder that encodes only visible tokens and reconstructs masked tubelets in pixel space under a mean squared error (MSE) objective (Fig.~\ref{fig:framework}b). Seven echo-specific encoders are trained on the training set only: uniform masking (50, 75, 90, and 95\%) and motion-guided masking (50, 75, and 90\%) (Appendix, Pretraining). Controls include random initialization and four general-domain baselines (VideoMAE-K400/-SSv2, ViViT-Kinetics, ViT-ImageNet).

Before volume supervision, four probes ask whether the frozen encoder has learned what the read-out will need (Fig.~\ref{fig:framework}c). Expert human tracings of the left ventricular (LV) endocardial border at ED and ES in EchoNet-Dynamic \cite{Ouyang2020} supply the phase references and the anatomical proxy for spatial pointing. Where required, probe heads are fitted on the training set and evaluated on the validation set while the encoder remains frozen. Specifically, the four probes test:

\begin{itemize}\setlength{\itemsep}{1pt}\setlength{\parskip}{0pt}\setlength{\parsep}{0pt}
  \item \textbf{Temporal context (c1):} how far chunk embeddings shift, $\Delta d$, under local frame shuffling.
  \item \textbf{Phase localization (c2):} whether a linear read-out can locate the ED and ES chunks among the 16 (chance $1/16$).
  \item \textbf{Shared-scalar soft extrema (c3):} whether opposing selectors fitted to one scalar per chunk rank the traced phase among their three highest-weighted chunks, and how sharply they concentrate (entropy $H(w)$).
  \item \textbf{Spatial pointing (c4):} whether the most-attended patch falls inside a wall ring derived from the tracings---an adaptation of the ``pointing game'' \cite{Zhang2016ExcitationBackprop}.
\end{itemize}

Probes c1--c3 use five seeds on 205 validation-set studies whose traced ED and ES frames fall in different chunks. Probe c4 is training-free and uses 477 validation studies with two traced frames; chance is the ring's share of the patch grid (Appendix, Spatial pointing).

\subsection{Learning a Volume--Time Analog}\label{sec:shared-mil}

A typical echocardiographic sequence depicts several cardiac cycles, but carries only a study-level volume pair \cite{Lang2015ChamberQuantification}. Each sampled window therefore inherits the reported EDV--ESV pair, even if the traced frames fall outside it. This lends itself to multiple-instance learning (MIL), where supervision is provided at the level of a bag rather than its individual instances \cite{Dietterich1997MIL,Ilse2018AttentionBasedMIL}. We treat each sampled window as a bag of temporal chunks.

Because these targets describe opposing extrema of the same physiological process, we construct a representation shared by both. A multilayer perceptron (MLP), applied identically to each chunk embedding $z_t$, produces five latent volume coordinates $v_{qt}$, indexed by quantile level $q\in\{0.05,0.25,0.50,0.75,0.95\}$ (Fig.~\ref{fig:framework}d1--d2). Across 16 chunks, these coordinates form the five trajectories of our volume--time analog. We read both volumes from each trajectory using opposing soft-extremum pooling with sharpness $\alpha>0$:

\vspace{-0.8\baselineskip}
{\small
\[
\begin{aligned}
w^{\mathrm{ED}}_{qt}&=\frac{\exp(\alpha v_{qt})}{\sum_j\exp(\alpha v_{qj})}, &
w^{\mathrm{ES}}_{qt}&=\frac{\exp(-\alpha v_{qt})}{\sum_j\exp(-\alpha v_{qj})},\\
\widehat{\mathrm{EDV}}_q&=\mu+\sigma_V\sum_t w^{\mathrm{ED}}_{qt}v_{qt}, &
\widehat{\mathrm{ESV}}_q&=\mu+\sigma_V\sum_t w^{\mathrm{ES}}_{qt}v_{qt},
\end{aligned}
\]
}\vspace{-0.3\baselineskip}

\noindent where $\mu$ and $\sigma_V$ are the mean and standard deviation of the concatenated EDV and ESV training labels. Opposing weights on a shared trajectory guarantee $\widehat{\mathrm{EDV}}_q \geq \widehat{\mathrm{ESV}}_q$ at every quantile. The analog is learned through the very measurements read from it: supervision constrains its pooled extrema, not pointwise volumes or quantiles (Section~\ref{sec:limitations}).

The selector weights soften the clinical choice of largest and smallest cavity \cite{Lang2015ChamberQuantification}: as $\alpha$ increases, the read-outs move from averaging toward hard extrema. We adopt intermediate sharpness, allowing multiple candidate chunks to contribute rather than committing to a single one. Because the trajectory and its read-out are learned jointly, the latent amplitude can compensate for pooling-induced shrinkage (Section~\ref{sec:results-temporal-tests}).

\subsection{Training and Model Selection}\label{sec:training-selection}

Training comprises two development phases and a third for external adaptation (Phase~3; Q3). Phase~1 establishes the read-out on the frozen pretrained representation, ramping $\alpha$ from 1 to 12 by a cosine schedule over the first 30\% of steps, then holding it fixed (Fig.~\ref{fig:framework}d3). Phase~2 jointly fine-tunes the encoder and read-out with layer-wise learning-rate decay.

For each volume, the read-out minimizes the pinball loss \cite{Koenker1978RegressionQuantiles}, $\ell_q(u)=\max(qu,(q-1)u)$, where $q$ denotes the target quantile level ($q=0.50$ for the median) and $u=y-\hat y_q$ is the prediction residual. Losses are averaged over quantiles and summed over EDV and ESV (Fig.~\ref{fig:framework}d4), with light penalties on median-trajectory roughness and quantile crossing.

We select models by minimizing approximate continuous ranked probability score (CRPS) on centered validation windows: the trapezoidal integral of twice the pinball loss over five quantile levels (0.05--0.95), averaged over EDV and ESV and divided by $\sigma_V$ (Fig.~\ref{fig:framework}d5). Hyperparameters are selected by Bayesian search on validation CRPS (Appendix, Hyperparameter search).

\subsection{Inference: From Windows to an EF Distribution}\label{sec:window-temporal}

Inference slides windows every 16 frames, anchoring the last at the clip end, with $\alpha=12$ (Fig.~\ref{fig:framework}d6). We rank windows by median-selector concentration,

\vspace{-0.5\baselineskip}
\[
C=1-\frac{H(w^{\mathrm{ED}}_{0.5})+H(w^{\mathrm{ES}}_{0.5})}{2\log 16},\qquad H(w)=-\sum_t w_t\log w_t,
\]
\noindent and average volume quantiles across the three highest-$C$ windows (all windows if fewer than three). Concentration reflects the sharpness of temporal selection rather than single-beat coherence. Soft extrema mirror clinical frame selection within windows, just as window averaging echoes measurement across multiple cycles \cite{Lang2015ChamberQuantification}. Neither operation, however, constrains opposing extrema to the same beat or overlapping windows to distinct cycles.

The averaged quantiles define piecewise-linear volume quantile functions (Fig.~\ref{fig:framework}d7). These marginals alone do not determine the EF distribution; we couple them through a Gaussian copula with latent correlation $\rho$ (Fig.~\ref{fig:framework}d8). Holding the volume quantiles fixed, we select $\rho$ by minimizing EF CRPS on the validation set \cite{Gneiting2007ProperScoringRules}: $\rho=0.82$ (95\% bootstrap interval 0.81--0.84), held fixed in subsequent evaluations. Two thousand paired draws, clipped to $0\le \mathrm{ESV}\le \mathrm{EDV}$, yield $\mathrm{EF}_i=100(1-\mathrm{ESV}_i/\mathrm{EDV}_i)$ and hence the 50\% and 90\% EF intervals. The point estimate is computed from the median volumes and is independent of $\rho$.

\subsection{Datasets and Reference Conventions}\label{sec:datasets}

Development and primary evaluation use the EchoNet-Dynamic dataset \cite{Ouyang2020}: 10,029 apical four-chamber (A4C) studies with expert-traced ED/ES frames and study-level volumes, following its published training/validation/test splits (7,464 / 1,288 / 1,277 studies). Pretraining uses only the training split; read-out fitting, model selection, and frozen-encoder probes use the development splits.

The external evaluation cohort comes from MIMIC-\hspace{0pt}IV-\hspace{0pt}ECHO-\hspace{0pt}Ext-\hspace{0pt}LVVOLUMES-\hspace{0pt}A4C-\hspace{0pt}ROI v1.0.0 \cite{Ekambaram2026MIMICIVECHOExtLVVOLUMES}, derived from MIMIC-\hspace{0pt}IV-\hspace{0pt}ECHO \cite{Gow2023MIMICIVECHO,Pollard2026PhysioNet}. The full cohort comprises 1,059 studies (806 patients) with a single-plane A4C reference $Y_{\mathrm{A4C}}$; a paired subset of 1,018 studies (781 patients) also carries a biplane reference $Y_{\mathrm{biplane}}$. All models receive only A4C video, whereas the biplane reference incorporates both apical four- and two-chamber views. External evaluation thus shifts the image domain and, against biplane references, the measurement convention. Without phase labels, cohort-level evaluation is restricted to volumes and EF. Unless stated otherwise, external results are zero-shot (no fitting to external labels). The Health Research Ethics Committee of Stellenbosch University approved this study (S24/11/312); secondary analysis of de-identified data required no additional participant consent.

\section{Experiments}\label{sec:experiments}

The experiments and results (Section~\ref{sec:results}) are organized by five questions:
\textbf{Q1}~Does pretraining encode cardiac phase and attend to the ventricular wall before volume supervision? (\ref{sec:results-repr})
\textbf{Q2}~What is gained or lost by reading both volumes from a shared trajectory? (\ref{sec:results-readout})
\textbf{Q3}~What do the exposed volumes reveal under external shift, and what does adaptation change---scale or convention? (\ref{sec:results-principal}, \ref{sec:results-ref-audit})
\textbf{Q4}~How well calibrated are the EF intervals, and how sensitive are they to volume dependence? (\ref{sec:results-uncertainty})
\textbf{Q5}~Does the learned analog track ventricular dynamics and preserve single-beat coherence? (\ref{sec:results-temporal-tests})

\textbf{Initialization (Q1).} The selected encoder (uniform-90), random initialization, and VideoMAE-Base (Kinetics-400, SSv2) were fine-tuned on identical schedules, each selected by validation CRPS. Ridge regression on mean-pooled frozen chunk embeddings tested linear access to EDV information.

\textbf{Read-out comparison (Q2).} The six read-outs in Table~\ref{tab:readout-comparison} share the encoder, inputs, hyperparameter-search budgets (Appendix, Hyperparameter search), and centered-window evaluation. CLS denotes the classification token; decoupled selectors share values but learn separate selector logits.

\textbf{External adaptation and reference convention (Q3).} Phase~3 adapted on the paired subset, learning either the guideline-preferred $Y_{\mathrm{biplane}}$ \cite{Lang2015ChamberQuantification} or $Y_{\mathrm{A4C}}$, with identical inputs, folds, checkpoint, schedule, and inference. Neither reference was treated as ground truth. Nested patient-level cross-validation yielded out-of-fold predictions scored against both references, with both arms repeated under a second seed (Appendix, External adaptation). Convention uptake was assessed by regressing between-arm prediction differences on paired reference differences, supported by correlation, size adjustment, affine recalibration, and same-target repeats.

\textbf{Uncertainty (Q4).} With $\rho$ selected on the validation set and the volume quantiles fixed, EF coverage was recomputed for $\rho\in\{0,0.4,0.82,0.95\}$ with common random numbers, and the correlations $\rho^*$ required to match each nominal coverage level were found per cohort as diagnostics (Appendix, Uncertainty).

\textbf{Temporal analyses (Q5) and the illustrative case.} We stitched median-indexed trajectories from the fixed Phase~2 model and compared them with cavity area from EchoNet-Dynamic's contour-supervised segmentation model \cite{Ouyang2020}---a model-derived reference. We assessed nearest-event timing against traced phases using identical detectors and read volumes directly from the analog. Global selector peaks were then tested against traced phases (1,264 studies), and descending limbs against permutation nulls (243 studies with phase intervals exactly on the sampling grid). Finally, we compared pooling within one limb with selector pooling and hard extrema (Appendix, Temporal analyses). For one external study, we computed pixel-level Integrated Gradients \cite{Sundararajan2017IG} for median EDV and ESV in each model's highest-$C$ window against a repeated temporal-mean baseline. We summed the attributions to tubelets, assessed numerical completeness, and took their difference to attribute predicted excursion (Fig.~\ref{fig:cases}).

\textbf{Statistics.} Bracketed bounds following estimates denote 95\% percentile bootstrap confidence intervals (CIs), unless otherwise stated. Bootstraps resample studies in EchoNet-Dynamic and patients in the external cohort, preserving paired predictions (Appendix, Statistics and comparators). Agreement and association are characterized by signed bias (prediction minus reference), mean absolute error (MAE), Pearson correlation, and prediction-on-reference slope; discrimination of reduced EF (reference $<50\%$ \cite{Kober2026ESCGuidelinesHF}) by area under the receiver operating characteristic curve (ROC-AUC). Paired differences in EF MAE are contextualized against half the reported median repeat-acquisition EF disagreement \cite{Ouyang2020}: 2.3~pp for monoplane and 2.6~pp for biplane measurements.

\section{Results}\label{sec:results}

\subsection{Representation}\label{sec:results-repr}

\begin{figure}[t]
  \centering
  \includegraphics[width=\columnwidth]{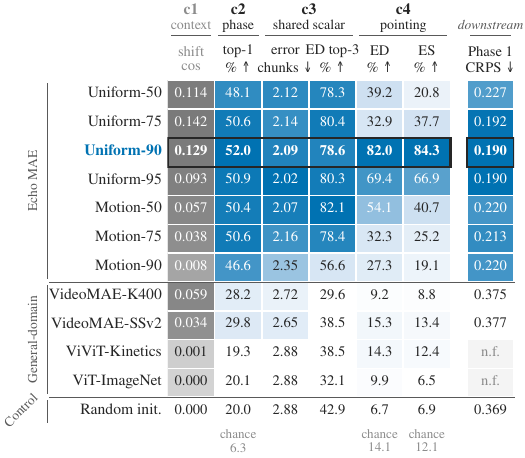}
  \caption{Frozen-encoder profile before volume supervision, by probe (c1--c4, Fig.~\ref{fig:framework}c), with Phase~1 validation CRPS as a downstream reference. Chance is printed beneath the columns. Shading runs per column from random initialization (white) to the best encoder and is not a score; context shift (gray) is a level, not a quality. Outlined: uniform-90, the encoder of EchoVerse. n.f.: not fine-tuned. Correlations use unrounded values.}
  \label{fig:encoder}
  \vspace{-0.5\baselineskip}

\end{figure}

Before volume supervision, the encoder already knew \textit{where} and \textit{when} to look. In the 477-study pointing cohort, wall-ring patches derived from human tracings occupied 14.1\% (ED) and 12.1\% (ES) of the patch grid---the chance hit rates. Uniform-90 achieved 82.0 [78.4, 85.3]\% at ED and 84.3 [80.9, 87.4]\% at ES, substantially exceeding motion-90 and the general-domain and random controls (Fig.~\ref{fig:encoder}). Increasing masking to 95\% yielded comparable Phase~1 validation CRPS (0.190) but weaker anatomical concordance (69.4\%/66.9\% pointing), favoring uniform-90 for structural inspectability.

Linear phase-localization accuracy reached 52.0\% for uniform-90, 50.6\% for motion-75, and 20.0\% for randomly initialized encoder features (Fig.~\ref{fig:encoder}). Across the ten fine-tuned configurations, higher ED top-three localization (c3) was associated with lower Phase~1 validation CRPS (Spearman $\rho=-0.806$, exact permutation $p=0.0072$); the association weakened within the seven echo-pretrained arms ($\rho=-0.46$, $p=0.30$).

The generic video encoders contained linearly accessible EDV-related information, yet failed under matched nonlinear fine-tuning. Ridge regression on frozen embeddings predicted reference EDV at $r=0.620$ and $0.584$ for K400 and SSv2, versus $0.489$ for random features and $0.810$ for uniform-90. Under nonlinear fine-tuning, correlations were \num[mode=text]{-0.061} and 0.078 for the generic encoders, versus $0.877$ for echo-specific pretraining. Their predicted EDV dispersion collapsed (SD 0--0.03~mL versus 37.19~mL), consistent with the low angular dispersion of their pooled embeddings (mean cosine distance 0.010--0.011 versus 0.476). Validation CRPS reached 0.190 and 0.171 for EchoVerse in Phases~1 and~2, respectively, versus 0.37 for the controls.

\subsection{Read-out Comparison}\label{sec:results-readout}

\begin{table}[!t]
\caption{Read-out comparison under matched search budgets}
\label{tab:readout-comparison}
\centering
\setlength{\tabcolsep}{3pt}
\renewcommand{\arraystretch}{1.15}
\scriptsize
\begin{tabular}{lrrrrrr}
\toprule
 & \multicolumn{3}{c}{Internal test} & \multicolumn{3}{c}{\shortstack{External cohort\\($Y_{\mathrm{biplane}}$)}} \\
\cmidrule(lr){2-4}\cmidrule(lr){5-7}
Read-out & \shortstack{EDV\\MAE} & \shortstack{ESV\\MAE} & \shortstack{EF\\MAE} & \shortstack{EDV\\MAE} & \shortstack{ESV\\MAE} & \shortstack{EF\\MAE} \\
\midrule
Direct EF (CLS token) & --- & --- & 3.80 & --- & --- & 7.19 \\
Direct EF (attention pooling) & --- & --- & 3.77 & --- & --- & 7.32 \\
Separate heads (CLS token) & 16.97 & 9.00 & 4.22 & 40.40 & 18.93 & 7.39 \\
Separate heads (attention pooling) & 16.10 & 8.50 & 4.26 & 40.35 & 18.83 & 7.47 \\
Decoupled selectors & 16.46 & 8.72 & 4.40 & 40.89 & 18.35 & 7.80 \\
Shared trajectory (EchoVerse) & 16.09 & 8.68 & 5.63 & 39.86 & 16.98 & 9.50 \\
\bottomrule
\end{tabular}
\par\vspace{3pt}
\parbox{\columnwidth}{\footnotesize\raggedright
All read-outs use the centered window. Volume MAEs are in mL, EF MAE in percentage points. External results use the biplane reference. The reported multi-window model is evaluated separately
(Section~\ref{sec:results-principal}).}
\vspace{-0.8\baselineskip}
\end{table}

The read-out comparison reveals a trade-off between constituent accuracy and agreement on their derived ratio (Table~\ref{tab:readout-comparison}). Internally, the shared trajectory and attention-pooled volume heads achieved similar constituent MAEs (paired CIs spanning zero), yet the shared trajectory had the largest EF error (5.63~pp). Externally, it achieved the lowest EDV and ESV MAEs of the four volume read-outs (paired CIs excluding zero), yet again had the largest EF error (9.50~pp). Closer agreement on the constituents did not buy closer agreement on their ratio---however, the exposed constituents allow us to examine why.

Internally, the shared trajectory underestimated EDV by 4.62~mL and overestimated ESV by 0.69~mL, compressing the pooled \emph{volume excursion} ($\widehat{\mathrm{EDV}}-\widehat{\mathrm{ESV}}$, a stroke-volume analog whose opposing extrema may span beats) by 5.31~mL.

\subsection{Internal and External Performance}\label{sec:results-principal}

On the internal test set, EchoVerse achieved EDV MAE 15.82~mL [14.93, 16.71], ESV MAE 8.41~mL [7.91, 8.94], and EF MAE 4.60~pp [4.38, 4.82], with EF correlation 0.887, bias \num[mode=text]{-1.99}~pp, and ROC-AUC 0.96 for reference EF below 50\% \cite{Kober2026ESCGuidelinesHF}. Against the external biplane reference, CoReEcho and PanEcho achieved lower EF MAE than zero-shot EchoVerse, while differences from the EchoNet-Dynamic model and EchoGNN were unresolved (Table~\ref{tab:external-ef}). Across both reference conventions, upper confidence bounds on excess EF MAE remained below half the reported median repeat-acquisition disagreement (maximum 0.92~pp A4C and 1.09~pp biplane).

\begin{table}[!t]
\caption{External EF benchmarks from A4C inputs}
\label{tab:external-ef}
\centering
\setlength{\tabcolsep}{3pt}
\renewcommand{\arraystretch}{1.1}
\footnotesize
\begin{tabular}{lrrrrc}
\toprule
 & \multicolumn{2}{c}{A4C ref.} 
 & \multicolumn{3}{c}{Biplane reference} \\
\cmidrule(lr){2-3}\cmidrule(lr){4-6}
Model & MAE & AUC & MAE & AUC & $\Delta$MAE [95\% CI] \\
\midrule
CoReEcho & 8.55 & 0.86 & 7.45 & 0.86 & $+$0.72 {\scriptsize[0.36, 1.09]} \\
PanEcho & 8.77 & 0.84 & 7.72 & 0.83 & $+$0.45 {\scriptsize[0.06, 0.85]} \\
EchoNet-Dynamic & 8.93 & 0.85 & 8.01 & 0.85 & $+$0.16 {\scriptsize[$-$0.22, 0.54]} \\
EchoGNN & 9.18 & 0.81 & 8.03 & 0.82 & $+$0.15 {\scriptsize[$-$0.24, 0.54]} \\
MCSDR & 10.18 & 0.82 & 9.26 & 0.82 & $-$1.08 {\scriptsize[$-$1.50, $-$0.67]} \\
EchoCLIP & 10.66 & 0.76 & 10.02 & 0.74 & $-$1.85 {\scriptsize[$-$2.49, $-$1.21]} \\
UVT & 11.52 & 0.74 & 10.82 & 0.75 & $-$2.65 {\scriptsize[$-$3.11, $-$2.17]} \\
\midrule
EchoVerse, zero-shot & 9.09 & 0.83 & 8.17 & 0.84 & --- \\
\multicolumn{3}{l}{EchoVerse, Biplane-adapted} 
& 7.49 & 0.86 & --- \\
\bottomrule
\end{tabular}
\par\vspace{3pt}
\parbox{\columnwidth}{\footnotesize\raggedright
A4C reference: $n=1{,}059$; biplane: $n=1{,}018$. MAE in percentage points; AUC for reference EF $<50\%$. $\Delta$MAE is zero-shot EchoVerse minus comparator for the biplane reference (95\% patient-clustered bootstrap CI). Comparators use released weights without retraining; original training cohorts vary in scale and inference protocols differ. Only adapted EchoVerse is fitted to external labels for this evaluation.}
\vspace{-0.5\baselineskip}
\end{table}

\begin{figure}[t]
  \centering
  \includegraphics[width=\columnwidth]{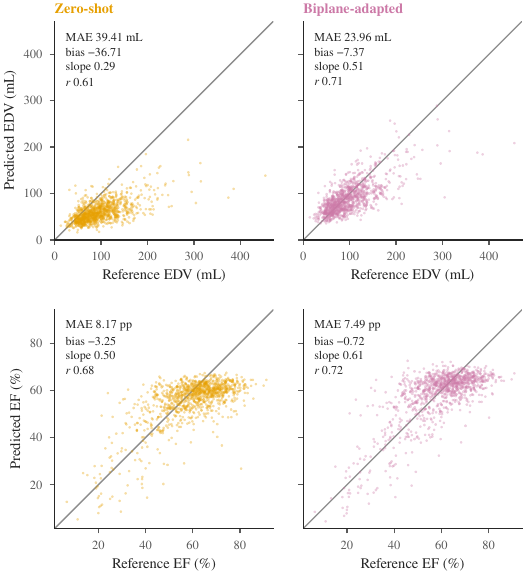}
  \caption{External generalization and adaptation against biplane references. Rows show EDV (top) and EF (bottom); columns show zero-shot (left) and nested Biplane-adapted predictions (right). Each panel reports MAE, signed bias (prediction minus reference), prediction-on-reference slope and Pearson's $r$. The diagonal marks identity; axis limits are shared within each row.}
  \label{fig:external}
  \vspace{-0.5\baselineskip}
\end{figure}

Inspecting the constituent volumes revealed what EF agreement concealed (Fig.~\ref{fig:external}, left). Against biplane references, zero-shot EDV and ESV MAEs were 39.41 and 17.55~mL (biases \num[mode=text]{-36.71} and \num[mode=text]{-14.58}~mL). PanEcho, despite pretraining on 1.2~million multi-institutional videos and achieving lower volume MAEs (31.89 and 16.66~mL), still underestimated EDV by 24.3~mL: the scale error concealed by EF was not peculiar to EchoVerse. EchoVerse's EDV correlation fell from 0.877 internally to 0.611 externally, while its prediction-on-reference slope fell from 0.713 to 0.294: ventricular size differences were not just noisier, but markedly compressed.

After nested biplane adaptation, EDV and ESV MAEs decreased to 23.96 and 12.90~mL, with substantially reduced biases (\num[mode=text]{-7.37} and \num[mode=text]{-2.37}~mL). The EDV prediction-on-reference slope increased to 0.51 (Fig.~\ref{fig:external}). EF MAE fell to 7.49~pp (paired change \num[mode=text]{-0.688}~pp [\num[mode=text]{-0.974}, \num[mode=text]{-0.402}]), and ROC-AUC increased to 0.86 (change 0.023 [0.008, 0.038]). Despite EF mean-bias correction (\num[mode=text]{-3.25} to \num[mode=text]{-0.72}~pp), proportional bias persisted (difference-on-mean slope \num[mode=text]{-0.36} to \num[mode=text]{-0.18}), and 95\% limits of agreement narrowed only modestly (\num[mode=text]{-22.5}/\num[mode=text]{+16.0} to \num[mode=text]{-19.1}/\num[mode=text]{+17.7}~pp). Adaptation corrected mean bias more readily than responsiveness to reference variation.

\subsection{Reference Convention}\label{sec:results-ref-audit}

 Across the 1,018 paired studies, biplane and A4C references showed little systematic offset (EDV, biplane minus A4C: \num[mode=text]{-2.14}~mL), yet their mean absolute disagreements were 10.97~mL (EDV), 5.81~mL (ESV), and 5.21~pp (EF). Convention therefore matters at the individual study level, but cannot explain the large zero-shot volume bias.

\begin{table}[!t]
\caption{External adaptation: reference convention and predictive intervals}
\label{tab:convention-adaptation}
\centering
\setlength{\tabcolsep}{2.6pt}
\renewcommand{\arraystretch}{1.1}
\footnotesize
\begin{tabular}{lccccc}
\toprule
 & \multicolumn{3}{c}{MAE, A4C / biplane reference} & \multicolumn{2}{c}{EDV 90\% PI} \\
\cmidrule(lr){2-4}\cmidrule(lr){5-6}
Model & EDV & ESV & EF & width & cov. \\
\midrule
Zero-shot       & 41.71 / 39.41 & 17.95 / 17.55 & 9.10 / 8.17 & 52.2 & 0.474 \\
A4C-adapted     & 26.00 / 24.35 & 13.75 / 13.11 & 8.45 / 7.53 & 90.2 & 0.861 \\
Biplane-adapted & 26.12 / 23.96 & 13.78 / 12.90 & 8.48 / 7.49 & 82.5 & 0.835 \\
\bottomrule
\end{tabular}
\par\vspace{3pt}
\parbox{\columnwidth}{\footnotesize\raggedright
Volume errors and interval widths in mL, EF errors in percentage points; $n=1{,}018$. Adapted predictions are out-of-fold (seed~42); EDV prediction intervals (PI) evaluated against the biplane reference. Findings were consistent across seeds. Table~\ref{tab:external-ef} uses the full A4C cohort.}
\vspace{-0.5\baselineskip}
\end{table}

Both adaptation arms achieved similar gains against either reference (Table~\ref{tab:convention-adaptation}). Even affine recalibration of A4C-adapted EDV predictions approached biplane adaptation (MAE difference 0.35~mL [\num[mode=text]{-0.01}, 0.71]). A subtle convention imprint nevertheless emerged: between-arm prediction differences scaled with reference differences at 0.062 [0.035, 0.088] for EDV and 0.085 [0.051, 0.120] for ESV (mL/mL), persisting across seeds and after size adjustment, but absent in same-target controls. No EF imprint was resolved ($r=0.032$ [\num[mode=text]{-0.024}, 0.091]). Convention also manifested in predictive spread: A4C supervision yielded wider EDV intervals and greater biplane coverage. Adaptation primarily recalibrated scale, with limited uptake of the new convention.

\subsection{Uncertainty}\label{sec:results-uncertainty}

Despite internal undercoverage of the constituent volume intervals (EDV 0.449/0.859; ESV 0.453/0.871 for 50\%/90\% targets), EchoVerse approached nominal EF coverage (0.507/0.902) at the validation-selected $\rho=0.82$. With volume quantiles fixed, varying $\rho$ from 0 to 0.95 reduced internal 90\% EF coverage from 0.997 to 0.687. Against $Y_{\mathrm{biplane}}$, zero-shot 90\% volume coverage fell to 0.47 (EDV) and 0.60 (ESV), recovering to approximately 0.83 after adaptation.

Zero-shot 90\% EF coverage against biplane references was 73.3\% for EchoVerse and 41.6\% for MCSDR. After adaptation, EchoVerse's coverage reached 83.0\%. Higher coverage alone does not establish calibration. The post hoc correlations $\rho^*$ required to match nominal 50\%/90\% coverage were 0.82/0.82 internally, 0.53/0.43 against $Y_{\mathrm{A4C}}$, 0.60/0.52 against $Y_{\mathrm{biplane}}$, and 0.74/0.71 after adaptation. Externally, the dependence required to match 50\% coverage no longer matched that required for 90\% coverage.

\begin{figure*}[t]
  \centering
  \includegraphics[width=\textwidth]{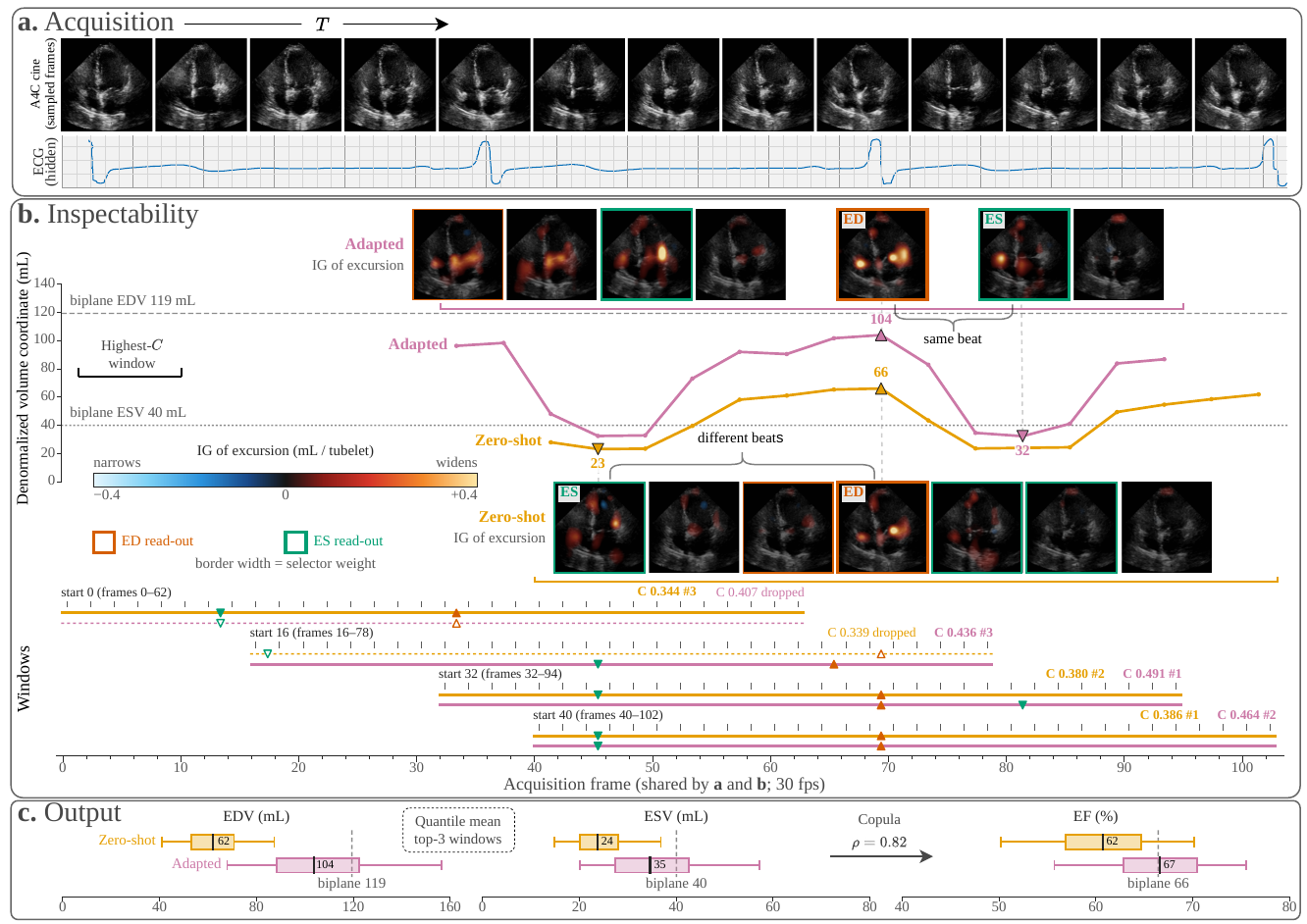}
  \caption{One external study, read end to end (104 frames at 30 frames/s; biplane EDV/ESV 119/40~mL, EF 66.4\%). (a)~Sampled A4C cine and hidden acquisition ECG share the frame axis in (b). (b)~Integrated Gradients of volume excursion (EDV$-$ESV) in each model's highest-$C$ window (colored brackets), relative to a repeated temporal-mean frame (EDV~$\approx$~ESV). Warm pixels widen the excursion; borders indicate read-out (vermilion ED, green ES; width $\propto$ selector weight). Median-indexed trajectories ($\mu+\sigma_V v_{0.5,t}$, mL; amplitude depends on $\alpha$) expose selector peaks and beat coherence (curly brackets). Dashed guides align frames with trajectories. Below, four windows at $s=2$ show sampled frames (ticks), concentration ranks and ED/ES selector peaks ($\blacktriangle$/$\blacktriangledown$ at chunk centers); solid/filled denotes retention, dashed/hollow exclusion. (c)~Top-three-$C$ volume quantiles averaged, with EF intervals from copula draws (boxes q25--q75, whiskers q05--q95, line median; numbers: rounded reported estimates).}
  \label{fig:cases}
  \vspace{-0.5\baselineskip}
\end{figure*}

\textbf{One study, read end to end.} Fig.~\ref{fig:cases} follows a held-out external cine through the model in clinical reading order. Both highest-$C$ windows placed ED near the same R wave on the hidden ECG (Fig.~\ref{fig:cases}a,b). With successive R waves defining cycles, zero-shot ES preceded ED (chunk center 45), whereas adapted ES followed within the same beat (81). Adapted selectors were more concentrated in all four windows, yet across both models only the adapted highest-$C$ window paired ED and ES in order within a beat. The trajectories share a cyclic form but not their scale. Despite markedly underestimated reported volumes (62/24 vs.\ 119/40~mL), zero-shot EF remained near the reference (61.8\% vs.\ 66.4\%). Adaptation lifted the trajectory (extrema 104/32~mL) and the reported volumes to 104/35~mL at an EF of 66.6\% (Fig.~\ref{fig:cases}c). Relative to baseline, attribution accounts for 37 of 40~mL of the zero-shot window's excursion and 64 of 68~mL after adaptation. In both models, attribution concentrates on the ventricular walls and mitral annulus at the selected ED and ES chunks, fading mid-cycle.

\subsection{Ventricular Dynamics and Temporal Coherence}\label{sec:results-temporal-tests}

\begin{figure}[!t]
  \centering
  \includegraphics[width=\columnwidth]{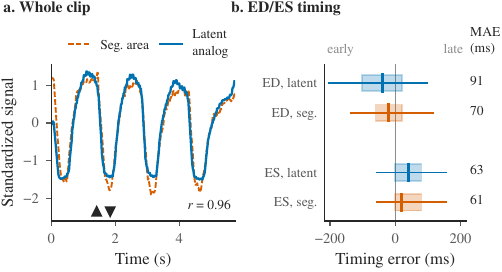}
  \caption{The trajectory between its extrema. (a)~The internal-test cine from Fig.~\ref{fig:framework}: weakly supervised latent analog and contour-supervised segmented cavity area, standardized within study ($r=0.96$, 89th percentile); $\blacktriangle$/$\blacktriangledown$ mark traced ED/ES. (b)~Timing errors (detected minus traced phase; $n=1{,}264$): boxes show IQR, ticks the median, and whiskers the 5th--95th percentiles.}
  \label{fig:consilience}
  \vspace{-0.5\baselineskip}
\end{figure}

Despite sparse volume supervision, the learned analog tracked cavity area estimated by EchoNet-Dynamic's contour-supervised segmentation model \cite{Ouyang2020} (Fig.~\ref{fig:consilience}a). On 1,264 internal-test studies, stitching under the original sliding-window schedule yielded a median zero-lag correlation of 0.904 with segmented area, rising to 0.923 (IQR 0.875--0.947) with validation-selected stitching. Brightness ($|r|=0.639$) and mismatched-study controls ($r=0.099$) showed weaker concordance. Against traced phases, ED/ES timing MAEs were 91/63~ms for the analog versus 70/61~ms for segmentation (Fig.~\ref{fig:consilience}b); paired differences in absolute error were 1.06 [0.70, 1.41] and 0.09 [\num[mode=text]{-0.08}, 0.26] frames, respectively.

Tracking the cavity was not the same as measuring its volume: even at the traced phases, a separately validation-selected point read-out compressed the excursion (EDV/ESV biases \num[mode=text]{-6.3}/\num[mode=text]{+1.9}~mL), increasing EF MAE by 2.19~pp [1.91, 2.48] over selector pooling across 1,232 paired studies.

Recognizing cardiac phases and pairing them coherently posed distinct challenges. The highest-$C$ window contained both annotations in 58.1\% of the 1,264 studies; global selector peaks matched ED and ES chunks exactly in 10.9\% and 12.4\%. On the 243-study exact-phase subset, however, the highest-excursion descending limb matched both phases within one chunk in 42.0\% versus 17.9\% under matched permutation nulls.

Across 1,277 internal-test studies, global maximum and minimum selectors belonged to the same descending limb in only 35.8\% of cases. Under fixed top-three-$C$ windows, restricting pooling to the deepest single limb reduced EF bias from \num[mode=text]{-1.987} to \num[mode=text]{-0.327}~pp without a resolved change in EF MAE (4.596 vs.\ 4.592~pp; paired change \num[mode=text]{-0.004}~pp [\num[mode=text]{-0.174}, \num[mode=text]{+0.159}]), whereas hard global extrema across all windows yielded the lowest numerical MAE (4.280~pp) despite pooling across distinct beats. Numerical EF accuracy and single-beat coherence are therefore dissociable.

\textbf{Selector sharpness.} Across training sharpness sweeps ($\alpha_{\mathrm{end}}=4\text{--}32$, three seeds), validation CRPS remained flat (0.188--0.190) as latent trajectory amplitude absorbed the pooling scale; increasing inference sharpness from $\alpha=12$ to $32$ lowered internal-test EF MAE from 4.60 to 4.26~pp via bias reduction while leaving adapted external-cohort MAE stable (7.45--7.49~pp for $\alpha\geq 12$).

\section{Discussion}\label{sec:discussion}

\subsection{What a Bedside Test Needs}\label{sec:discussion-bayes}

Acute care seldom affords the clinician the luxury of time or diagnostic certainty. In weighing competing hypotheses, the clinician must judge how far each new finding warrants a revision of diagnostic probabilities. The same EF of 52\% would become a different proposition were EchoVerse to report it alongside a 50\% prediction interval spanning 40--55\% and ventricular volumes of 208/100~mL. The interval straddles a clinically relevant EF threshold, while the volumes raise a separate question of ventricular enlargement. The volume--time analog, selected frames, and anatomical attribution provide further grounds for examining the measurement itself. Fig.~\ref{fig:cases} demonstrates why such examination matters: numerical agreement on EF coexisted with substantial volume underestimation and the selection of extrema from different beats. These observations may help the clinician judge how much weight the finding should carry in revising diagnostic probabilities.

\subsection{A Ratio Can Be Right for the Wrong Reasons}\label{sec:discussion-ontology}

What an \emph{accurate EF} means depends on what the model had to represent before producing it. A direct regressor may use any image statistic predictive of EF; EchoVerse instead seeks to represent the changing ventricular volume from which EF arises. The matched read-outs (Table~\ref{tab:readout-comparison}) reveal the cost and value of this structure: similar constituent errors internally, lower errors externally, yet poorer agreement on their ratio. Soft-extremum compression of the excursion makes part of that ratio error locatable. The significance of $\widehat{\mathrm{EDV}}\geq\widehat{\mathrm{ESV}}$ lies not in how often the ordering might otherwise be violated, but in its being guaranteed by construction.

\subsection{Recalibration, Not a New Convention}\label{sec:discussion-ref-convention}

Just as numerical agreement need not reveal what a model has measured, improved agreement after adaptation need not reveal what it has learned. Under external shift, severe ventricular underestimation coexisted with competitive EF accuracy in both EchoVerse and PanEcho (Table~\ref{tab:external-ef}, Fig.~\ref{fig:external})---potentially masking dilation \cite{Packer2024EFHF}. While masking vendor overlays closed off a route to acquisition-specific shortcuts, it took away the ruler---leaving EchoVerse to infer absolute size without explicit spatial calibration. Adaptation largely corrected this scale bias, but supervising with A4C or biplane targets, \emph{ceteris paribus}, yielded similar accuracy against either reference, with limited convention uptake in the volumes and none resolved in EF (Table~\ref{tab:convention-adaptation}). Thus, EchoVerse learned the external cohort's scale far more readily than its measurement convention, consistent with an information ceiling on recovering two views from one.

\subsection{Consilience: Imperfect Lines of Evidence That Agree}\label{sec:discussion-falsifiability}

In seeking a volume--time analog, we prescribed a relationship between the volumes, not the anatomy or timing through which it should be realized. Yet the learned representation bore traces of the physiological process: before volume supervision, our frozen encoder localized cardiac phase and attended to the ventricular wall far above chance (Fig.~\ref{fig:encoder}); generic video encoders, though linearly informative when frozen, collapsed under matched fine-tuning; the analog followed segmented cavity dynamics across the cine (Fig.~\ref{fig:consilience}); systolic limbs aligned with traced phases above permutation nulls; and excursion attribution gathered on ventricular walls and annulus at phases concordant with an unseen ECG (Fig.~\ref{fig:cases}). Although no single observation proves that the model represents cardiac mechanics, their consilience lends that interpretation weight. However, tracking did not confer volume calibration, nor did opposing extrema guarantee a coherent beat. \emph{Structural inspectability} is this commitment: to expose intermediate propositions that physiological evidence can support or refute.

\subsection{Uncertainty Belongs to the Measurement Pair}\label{sec:discussion-uncertainty}

Uncertainty in EF is not monolithic; it arises from the constituent volumes and the dependence joining them. Propagating uncertainty from EDV and ESV, rather than fitting intervals directly to EF, exposes the modeled aleatoric dispersion of each volume and the dependence between them. Consider a sonographer measuring the same cine twice: cycle choice, end-diastolic and end-systolic frame selection and endocardial delineation may all differ, yielding paired volumes rather than independent draws. Shared proportional variation cancels in EF, while differential variation may persist, motivating positive but imperfect dependence. Selecting $\rho$ via a proper scoring rule balances calibration and sharpness rather than maximizing coverage alone. Yet, just as accurate EF need not imply accurate constituent volumes, nominal EF coverage need not imply nominal volume coverage. With one reference pair per study, $\rho$ captures an effective predictive coupling rather than true inter-reader repeatability; that its coverage-matching value dropped under external shift and recovered after adaptation suggests that it reflects the model--reference pairing rather than physiology alone. Exposing both the volume quantiles and their coupling makes the modeled components of uncertainty inspectable and recalibratable for downstream clinical reasoning.

\subsection{Limitations}\label{sec:limitations}

First, pretraining was deliberately confined to a single development cohort to isolate architectural inductive bias, and downstream seed variability was quantified in Phase~3 and the Phase~1 sharpness sweep, while architectural comparisons remained conditional on selected checkpoints; epistemic uncertainty was not explicitly modeled. Multi-institutional pretraining and multi-seed ensembles are natural next steps. Second, concordance with segmentation-derived cavity area does not establish pointwise volume calibration; dense volume references, ECG-synchronized external cohorts, and cohort-level attribution studies remain necessary to examine intermediate volumes, beat coherence, and anatomical reliance. The internally selected coupling ($\rho$) also failed to preserve nominal external coverage. Finally, structural inspectability does not establish clinical utility: whether exposed volumes, predictive intervals, and trajectory provenance meaningfully alter clinicians' probability estimates or bedside management awaits prospective studies.

\section{Conclusion}\label{sec:conclusion}

Clinical AI has largely optimized for endpoint accuracy, asking whether a model matches a summary label rather than whether its measurement process is physiologically coherent. EchoVerse offers a different template: deriving a clinical ratio from a learned volume--time analog and coupled constituent distributions exposes the measurement pathway to examination, revealing failure modes that scalar metrics conceal. The challenge extends beyond echocardiography: where domain knowledge defines how a clinical finding is constructed, it should shape the machine learning architecture that produces it. Structural inspectability offers a practical path toward biomedical AI---where measurements can be examined before they are weighed as clinical evidence.

\section*{Acknowledgment}

The authors thank Lerissa Ekambaram for language editing and stylistic refinement. ChatGPT (OpenAI) and Claude (Anthropic) assisted with manuscript preparation, with Claude also supporting research code development. The authors reviewed all AI-assisted work and take full responsibility for its scientific accuracy and integrity.

\section*{Data and Code Availability}\label{sec:data-code-availability}

{\sloppy MIMIC-\hspace{0pt}IV-\hspace{0pt}ECHO-\hspace{0pt}Ext-\hspace{0pt}LVVOLUMES-\hspace{0pt}A4C-\hspace{0pt}ROI v1.0.0 and the EchoNet-Dynamic dataset are available from their respective publishers under institutional data-use agreements \cite{Ekambaram2026MIMICIVECHOExtLVVOLUMES, Ouyang2020}. Source code, versioned experiment configurations, preprocessing pipelines, and frozen-encoder probe suites are publicly archived at \url{https://github.com/Kamlin-MD/EchoVerse} (\href{https://doi.org/10.5281/zenodo.24310922}{doi:10.5281/zenodo.24310922}). The repository contains no patient imaging, identifiers, or record-level outputs; EchoVerse weights trained on EchoNet-Dynamic are withheld from public download under dataset-governance terms and are available to peer reviewers and academic researchers on request.\par}

\appendix
\section{Implementation Details}\label{sec:appendix}

\textbf{Preprocessing.} Frames are converted to grayscale before resizing and scaled to $[0,1]$. At EchoNet-Dynamic's median 50~frames/s, $s=2$ and $s=4$ span 1.24 and 2.48~s, respectively, accommodating multiple cardiac cycles in keeping with clinical averaging and prior video protocols \cite{Ouyang2020,Dai2023CyclicalSelfSupervision,Lang2015ChamberQuantification}. Training samples window starts uniformly each epoch; validation uses the centered window. Videos shorter than 32 frames ($n=3$, training) are zero-padded at the end and sampled at stride 1. For even strides, window starts align to even frames; the final window may end one frame early.

\textbf{Pretraining.} ViViT-Base masked autoencoder, training split only; 800 epochs, batch 16, AdamW (learning rate $6\times10^{-4}$, $\beta=(0.9,0.95)$, weight decay 0.05), 10,000 warm-up steps and cosine decay to $10^{-6}$. Motion-guided masking ranks tubelets by aggregated dense TV-L1 optical-flow magnitude between adjacent frames, masking the most mobile first.

\textbf{Read-out training.} Shared MLP (512 hidden units, dropout 0.2); first-difference roughness penalties $10^{-4}$/$10^{-3}$ (Phases~1/2), quantile-crossing penalty 0.01. Phase~1: frozen encoder, 20 epochs, batch 16, AdamW (learning rate $2.67\times10^{-4}$, weight decay 0.05), 5\% warm-up, light augmentation. Phase~2: full fine-tuning, 5 epochs, learning rate $1.90\times10^{-4}$, layer-wise decay 0.85, weight decay 0.1, 10\% warm-up. Selected epochs: 10/5 (CRPS 0.190/0.171).

\textbf{Hyperparameter search.} Bayesian search on validation CRPS used a development encoder; settings were fixed across initializations. Phase~1 (40 trials) searched learning rate, weight decay, head width, dropout, augmentation, and sharpness schedule (terminal $\alpha\in\{8,12,16\}$; ramp duration 20/30/50\%). Best CRPS across terminal $\alpha$ differed by $<10^{-3}$, below fixed-$\alpha$ seed variability (SD 0.0015). Each read-out (Table~\ref{tab:readout-comparison}) received 8 Phase~1 and 4 Phase~2 trials (shared trajectory: terminal $\alpha=16$). Sharpness sweeps used three seeds per terminal $\alpha\in\{4,\ldots,32\}$ and re-pooling of cached trajectories.

\textbf{External adaptation (Phase~3).} 15 epochs, learning rate $2\times10^{-5}$, layer-wise decay 0.85, weight decay 0.01, roughness weight $3\times10^{-4}$, $\alpha=12$. Five patient-disjoint outer folds stratified by biplane EDV decile (seed 42), with inner 80/20 patient-level splits; both arms repeated with seed 43. Convention effects required persistence across all four seed pairs and exceeding same-target repeat differences (post hoc criterion).

\textbf{Uncertainty.} Quantile functions use linear interpolation and constant tails beyond $q_{0.05}$ and $q_{0.95}$. Coverage-matching correlations $\rho^*$ were obtained by grid search (step 0.05, refined to 0.01; 500 draws per study).

\textbf{Temporal analyses.} Out-of-window annotations count as misses; limb prominence gates are 2~mL and 10\% of trajectory range. Nulls match stride and window; absent limbs revert to selector pooling. Offline stitching interpolates linearly between tubelet midpoints and aggregates overlaps across all windows. Across 90 configurations (stride 1--4 or length-set; step 1, 2, 4, 8, 16, 32; mean, taper, or median), median zero-lag correlation on 1,142 validation studies selected stride~1, step~4, mean; summed volume MAE at traced phases selected stride~3, step~1, taper. Mismatched controls pair different studies, truncated to the shorter clip. Same-type events are separated by at least 0.7 of the autocorrelation-estimated cycle (30--180 beats/min); timing uses acquisition frame rates. For point read-out, uncovered traced frames use the nearest covered value.

\textbf{Spatial pointing (Fig.~\ref{fig:framework}c4).} 477 validation studies with two human reference tracings, each within one frame of uniform 32-frame resampling. ED and ES are assigned to chunks of the earliest window containing both. The wall ring is the 8-pixel outward dilation ($3\times3$ structuring element) of the closed Simpson's-disc polygon at $112\times112$, minus the cavity. Patches with $\geq50\%$ ring occupancy qualify. Post-softmax received attention is averaged over queries and equally across all heads and layers, then normalized within each chunk. A hit requires the peak-attention patch inside the ring; chance is the ring fraction of the 196 patches. Study-level bootstrap intervals use 2,000 resamples; no tolerance is allowed \cite{Zhang2016ExcitationBackprop}.

\textbf{Statistics and comparators.} Cohort bootstraps use 2,000 resamples; the read-out comparison uses 10,000 paired study-level resamples (findings unchanged with 2,000 external patient-clustered resamples). Beat-read-out intervals are unadjusted for multiplicity; probe-to-downstream Spearman correlations are descriptive. Comparators required released weights, reproducible inference, and A4C-to-EF prediction. All ran zero-shot without frame-rate resampling, following the authors' inference protocols: EchoNet-Dynamic (beat averaging, clip average if no beat detected, target-cohort intensity normalization), UVT (whole-video regression), EchoCLIP (prompts), PanEcho (four averaged 16-frame clips), MCSDR (40-sample mean), CoReEcho (three averaged 36-frame clips at stride 4), and EchoGNN (averaged 64-frame clips).

\bibliographystyle{IEEEtran}
\bibliography{refs}

\end{document}